\documentclass[letterpaper, 10 pt, journal, twoside]{IEEEtran}

\usepackage{amsmath}
\usepackage{amssymb}
\usepackage{xfrac}

\usepackage{graphicx}

\usepackage{booktabs}
\usepackage{multirow}
\usepackage[hidelinks]{hyperref}
\usepackage{url}
\usepackage[capitalise,nameinlink]{cleveref}
\usepackage{siunitx}
\usepackage{xspace}

\makeatletter
\let\orig@makecaption\@makecaption
\long\def\@makecaption#1#2{%
  \ifx\@captype\@IEEEtablestring\orig@makecaption{#1}{#2}\else
  \vskip\abovecaptionskip
  \sbox\@tempboxa{\footnotesize #1.~~#2}%
  \ifdim\wd\@tempboxa>\hsize \orig@makecaption{#1}{#2}\else
  \hbox to\hsize{\hfil\box\@tempboxa\hfil}\fi
  \vskip\belowcaptionskip\fi}
\makeatother

\newcommand{\method}{Mamba4RIO\xspace}
\title{\LARGE \bf
Mamba4RIO: Learned 4D Radar-Inertial Odometry with Selective State Space Models
}

\author{Luca Oriolo, Davide Possenti, Stefano Arrigoni, Francesco Braghin%
\thanks{This work has been submitted to the IEEE for possible publication. Copyright may be transferred without notice, after which this version may no longer be accessible.}%
\thanks{The authors are with the Department of Mechanical Engineering, Politecnico di Milano, 20156 Milan, Italy. \emph{(Corresponding author: Davide Possenti, e-mail: davide.possenti@polimi.it.)}}%
}

\hypersetup{
    pdftitle={Mamba4RIO: Learned 4D Radar-Inertial Odometry with Selective State Space Models},
    pdfauthor={Luca Oriolo, Davide Possenti, Stefano Arrigoni, Francesco Braghin}
}

\begin{document}

\maketitle
\thispagestyle{empty}
\pagestyle{empty}

\begin{abstract}
4D imaging radar is robust to fog, rain, snow and darkness, but its point clouds are sparse and noisy, so that odometry must draw on a long temporal context; an inertial measurement unit (IMU) complements it at a high rate, but drifts. We present \method, a learned radar-inertial odometry in which selective state space models (Mamba) form the common temporal backbone of an inertial and a radar branch, each running at its own rate, at a cost linear in the sequence length and entirely causal. The two branches are fused per frame according to their learned uncertainty, while the rotation is obtained from the gyroscope and corrected by learned Kalman filters. The radar branch adapts its accumulation window to the point density and encodes the intensity by rank, which makes it independent of the sensor. On HeRCULES, \method lowers the mean absolute trajectory error by 86\% with respect to the strongest baseline. On MSC-RAD4R, with a different vehicle and radar, it reaches the lowest mean error zero-shot, and fine-tuning the inertial branch alone lowers it by a third. It runs at 60 fps on a desktop GPU. Code and pre-trained models will be released upon acceptance.
\end{abstract}


\vspace{-4mm}
\section{Introduction}
\label{sec:intro}

\IEEEPARstart{O}{dometry}, the incremental estimation of the ego-motion, is the backbone of autonomous navigation wherever the global navigation satellite system (GNSS) is unavailable or unreliable, as in tunnels and urban canyons. Cameras and LiDAR degrade in fog, rain, snow and darkness, whereas 4D imaging radar, which measures the range, azimuth, elevation and Doppler velocity of each return, operates through these conditions and observes the radial velocity of the scene directly. Its point clouds, however, are sparse and noisy: a scan contains a few hundred returns, corrupted by multipath and clutter, so that a single scan constrains the motion poorly and the estimate must draw on a temporal context.

An inertial measurement unit (IMU) complements the radar: it runs at a high rate and observes the rotation directly, but its double integration drifts fastest in the velocity, precisely the quantity that the Doppler measures. Model-based radar-inertial odometry (RIO) exploits this complementarity with hand-crafted models of the noise and of the environment~\cite{ekfriotc, yang2025gorio}, while learned radar odometry~\cite{li2025caoronet, equiro2026} estimates the motion between pairs of scans or over short windows.

Learning radar-inertial odometry raises four problems. The temporal context must span seconds, a horizon over which attention, quadratic in the sequence length, becomes costly. The two sensors run at rates an order of magnitude apart. The reliability of each sensor varies from frame to frame, with geometric degeneracies for the radar and bias drift for the IMU. Finally, a model trained on one radar should transfer to another, whose density and intensity channel differ.

We propose \method, a learned radar-inertial odometry built on selective state space models (SSMs)~\cite{gu2024mamba, mamba3_2026}, whose recurrence processes long sequences at a cost linear in their length. Our contributions are:
\begin{itemize}
    \item an odometry in which Mamba is the common temporal backbone of an inertial and a radar branch, each running at its own rate, and which is entirely causal;
    \item a per-frame fusion gated by the learned uncertainty of each branch, with the gyroscope rotation corrected by learned Kalman filters (KFs) for pitch, roll and yaw;
    \item a sensor-agnostic radar branch, with an accumulation window set by the point density and a rank encoding of the intensity, which enable zero-shot transfer;
    \item an evaluation on HeRCULES dataset~\cite{hercules2025}, where \method lowers the mean absolute trajectory error (ATE) by \qty{86}{\percent} with respect to the strongest baseline, and on MSC-RAD4R~\cite{choi2023mscrad4r}, where it reaches the lowest mean ATE zero-shot and fine-tuning the inertial branch alone lowers it by a third, at \qty{60}{fps} on an NVIDIA RTX 4090.
\end{itemize}

\section{Related Work}
\label{sec:related}

\subsection{Model-Based and Learning-Based Odometry}
\label{sec:rw_odometry}
Classical odometry estimates the ego-motion with explicit geometric and probabilistic models~\cite{cadena2016SLAM}. Exteroceptive scans are aligned by registration, with ICP~\cite{besl1992icp} or NDT~\cite{biber2003ndt}, while inertial measurements are integrated in Kalman filters or as preintegrated factors in factor graphs~\cite{forster2017preintegration}. These pipelines are accurate when their assumptions hold, but their noise models, thresholds and outlier rules are designed by hand for each sensor. Learning-based odometry replaces part of these models with networks trained on data: point encoders~\cite{qi2017pointnetpp} and point cost volumes~\cite{wu2020pointpwc} estimate the motion between consecutive clouds, inertial networks regress the motion from raw IMU windows~\cite{chen2018ionet} or learn the noise of a classical filter~\cite{brossard2020ai}, and multimodal networks weight the features of each sensor by their reliability~\cite{chen2019selective}. However, most learned odometry processes pairs of frames or short windows, since recurrent and attention-based models trade the temporal horizon against cost, and fuses the modalities at the feature level rather than weighting each estimate by a calibrated uncertainty.

\subsection{4D Radar Odometry}
\label{sec:rw_radar}
Model-based 4D radar odometry makes the uncertainty of the sparse returns explicit. 4DRadarSLAM~\cite{zhang20234dradarslam} registers scans with an adaptive probabilistic GICP, 4D-iRIOM~\cite{zhuang20234diriom} and EFEAR-4D~\cite{Wu2024efear} match each scan to a local submap to restore density, and EKF-RIO-TC~\cite{ekfriotc} fuses the Doppler ego-velocity with the IMU in an error-state filter that also estimates their time offset. Go-RIO~\cite{yang2025gorio} adds an uncertainty-aware ground model and a continuous preintegration of the radar velocity, and its successor~\cite{geomrio2026} propagates the uncertainty of both points and poses; FAR-RIO~\cite{farrio2026} models a range-dependent uncertainty, and ClaRO~\cite{clar2026claro} estimates the ego-motion from per-cluster Doppler residuals. These models must be specified by hand for each sensor and operating regime. Learning-based radar odometry adapts these architectures to the radar: 4DRO-Net~\cite{lu20244dronet} refines the motion from coarse to fine, CAO-RONet~\cite{li2025caoronet} completes the sparse cloud locally and associates points by feature similarity, and Equi-RO~\cite{equiro2026} enforces equivariance to rigid transformations. However, these networks estimate the motion between pairs of scans or over short windows, and use the radar alone, so that the sparsity of each scan and the lack of an inertial cue limit their accuracy.

\subsection{Selective State Space Models}
\label{sec:rw_ssm}
Structured SSMs~\cite{s4_model_2022} process long sequences through a linear recurrence. Mamba~\cite{gu2024mamba} makes its parameters input-dependent, so that the state retains or forgets each token according to its content, at a cost linear in the sequence length, and Mamba-3~\cite{mamba3_2026} introduces a trapezoidal discretisation and a MIMO update. PointMamba~\cite{pointmamba2024} extends these models to point clouds by serialising them along space-filling curves. In odometry, MambaVO~\cite{wang2024mambavo} refines visual correspondences with a Mamba module and SS-VIO~\cite{ssvio2026} fuses visual and inertial streams with a cross-modal SSM. CAO-RONet~\cite{li2025caoronet}, the only radar example, estimates the motion between pairs of scans and uses a Mamba block to aggregate local correlations and an SSM only to smooth its latent states over a window of a few frames. In all these works the SSM is an auxiliary module of a single stage or of a single modality. In \method, instead, Mamba is the whole temporal backbone: it encodes the inertial stream, the anchors of each scan, the radar frames and the fused sequence, with the two branches running at their own rates and fused per frame by their learned uncertainty.

\section{Methodology}
\label{sec:methodology}

\subsection{Overview and Problem Formulation}
\label{sec:overview}

\begin{figure*}[t]
    \centering
    \includegraphics[width=\textwidth]{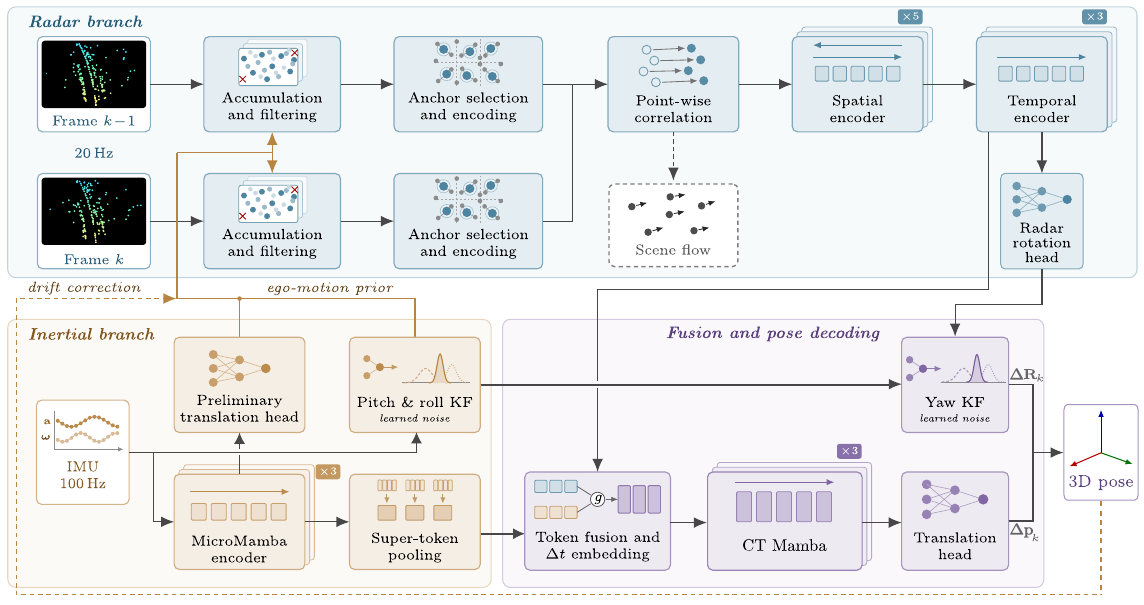}
    \caption{Architecture of \method. The inertial branch pools the IMU window into one token per radar frame and provides the preliminary ego-motion used to accumulate the radar scans; the radar branch encodes each accumulated cloud into one token. The two tokens are fused by their learned uncertainty and decoded by a continuous-time Mamba backbone into the translation, while the rotation is the gyroscope corrected by two learned Kalman filters.}
    \label{fig:arch}
\end{figure*}

\method estimates the ego-motion of a vehicle from an IMU and a 4D imaging radar, two
unsynchronised streams at different rates. The inertial stream is a sequence of samples
$\mathbf{u}_i = [\mathbf{a}_i^{\top}\ \boldsymbol{\omega}_i^{\top}]^{\top}$, specific force and angular rate in the
body frame, at times $t^{\mathcal{U}}_i$. The radar delivers unordered point sets $\mathcal{P}_k$ at times
$t^{\mathcal{P}}_k$, each return being described by its position $\mathbf{p}$, radial velocity $v_r$ and intensity
$\sigma$. Consecutive scans are accumulated in the frame of the most recent one (\cref{sec:radar}), and each return is
augmented with the ego-motion-compensated radial velocity
\begin{equation}
    \tilde{v}_r = v_r + \mathbf{d}^{\top} \mathbf{v}^{\text{ego}}, \qquad
    \mathbf{d} = \mathbf{p} / \lVert \mathbf{p} \rVert ,
    \label{eq:vcomp}
\end{equation}
with $\mathbf{v}^{\text{ego}}$ the sensor velocity estimated from the Doppler measurements of the scan; $\tilde{v}_r$
vanishes on the static structure of the scene and departs from zero on moving objects. The two streams are aligned
through the trigger index $\tau_k = \max \{ i : t^{\mathcal{U}}_i \leq t^{\mathcal{P}}_k \}$, the last inertial sample
before the $k$-th scan, which partitions the inertial stream into segments without resampling.

For every scan, \method estimates the relative pose
\begin{equation}
    \Delta \mathbf{T}_k = \begin{bmatrix} \Delta \mathbf{R}_k & \Delta \mathbf{p}_k \\ \mathbf{0}^{\top} & 1 \end{bmatrix}
    \in SE(3)
    \label{eq:pose}
\end{equation}
in decoupled form: a network regresses the translation $\Delta \mathbf{p}_k$ from both modalities, whereas the
rotation $\Delta \mathbf{R}_k$ is the integral of the gyroscope corrected by two learned KFs (\cref{fig:arch}).

\subsection{Inertial Branch}
\label{sec:inertial}

The translation is regressed by a learned encoder rather than preintegrated, since the dominant errors of automotive
IMUs, the thermal drift of the bias and the vibration of the chassis, are systematic and therefore learnable. The
rotation is instead the integral of the gyroscope, computed exactly on $SO(3)$, whose small and slowly varying errors
are estimated by a filter.

\textbf{Encoder.} The six raw channels are projected to dimension $d = 256$ together with
$s_i = \Delta t_i / \Delta t_{\text{ref}}$ and $\log s_i$, the ratio between the actual and a reference sampling
interval. The heads predict increments per reference interval, scaled by $s_i$, so that the branch operates at
sampling rates other than the training one. The window of \qty{2.56}{\second} (256 samples at \qty{100}{\hertz}) is fixed in duration rather than in samples, so that the encoder observes the same time span at any sampling rate of the sensor. It is processed by \emph{MicroMamba},
three pre-normalised residual layers alternating a Mamba-3 block, in multi-input multi-output form, and a SwiGLU
block, with RMSNorm. Its linear cost lets it observe the bias over hundreds of samples.

\textbf{Pitch and roll filter.} An error-state KF estimates the vertical in the body frame and the bias of the
gyroscope about the horizontal axes; it is propagated by the gyroscope and updated once per second with the mean
specific force. Since the accelerometer observes gravity only when the vehicle does not accelerate, its measurement
noise is scaled at every update $j$, following AI-IMU~\cite{brossard2020ai}, by
\begin{equation}
    f_j = 10^{\,3 \tanh \zeta_j}, \qquad \zeta_j = \operatorname{GRU}( \boldsymbol{\varphi}_1, \dots, \boldsymbol{\varphi}_j ),
    \label{eq:tilt_noise}
\end{equation}
where the GRU reads features of the motion, of the vibration and of the gyroscope--accelerometer disagreement. The heading bias is corrected in the fusion (\cref{sec:fusion}).

\textbf{Preliminary motion and super-tokens.} A head regresses a translation increment $\Delta \mathbf{p}_i$ per
sample. Over the segment $\mathcal{S}_k = \{ \tau_{k-1}+1, \dots, \tau_k \}$ the increments are composed with the
rotation steps $\Delta \mathbf{R}_i$ of the filter,
\begin{equation}
    \mathbf{p} \leftarrow \mathbf{p} + \mathbf{R} \, \Delta \mathbf{p}_i, \qquad
    \mathbf{R} \leftarrow \mathbf{R} \, \Delta \mathbf{R}_i, \qquad i \in \mathcal{S}_k ,
    \label{eq:compose}
\end{equation}
and give the relative pose used to accumulate the radar scans. At
every radar frame this dead reckoning is reset onto the pose of the full system, so that it runs free for
at most one radar period. The latent states of each segment are averaged into a \emph{super-token} $\mathbf{s}_k$,
aligned with the radar tokens by construction.

\subsection{Radar Branch}
\label{sec:radar}

The radar branch turns each pair of consecutive scans into a motion token. It processes the two scans with shared weights and expresses every motion quantity per reference interval of \qty{50}{\milli\second}, so that it does not depend on the radar rate.

\textbf{Accumulation and filtering.} The sensor velocity is estimated from each scan by RANSAC over the Doppler constraint
$v_{r,i} = - \mathbf{d}_i^{\top} \mathbf{v}^{\text{ego}}$ of the static returns~\cite{kellner2013instantaneous}.
Single scans are too sparse, so consecutive scans are accumulated up to a target density rather than a duration,
which a denser sensor reaches with fewer scans. The number of scans is
\begin{equation}
    n = \min \big( n_{\max},\ \max ( 1, \lfloor N_{99} / \bar{m} \rfloor ) \big) ,
    \label{eq:window}
\end{equation}
with $n_{\max}$ the scans of the training window of \qty{0.5}{\second}, 
$N_{99}$ the 99th percentile of the returns of the training clouds and $\bar{m}$ the median number of returns per scan, computed online since the start; after 100 scans the window changes only if its new value persists for 100 scans, so that it follows the sensor rather than the scene. This step makes the radar branch agnostic to the sensor: whatever its density and rate, the network receives clouds as dense as the training ones, with the window set from the data and no retraining or tuning, which is what allows the transfer to radars other than the training one. Past scans are compensated with the rotation of the pitch and roll filter, the vertical motion of the inertial branch and the horizontal motion integrated from the Doppler velocity, the only point at which inertial information enters the branch. Each scan is first restricted to the field of view of the sensor, removing the sidelobes and multipath reported outside it, and moving returns are kept only from the last two scans, so that moving objects leave no trails. In the accumulated cloud, the returns more than \qty{1}{\meter} below the sensor frame within \qty{50}{\meter}, mostly ground multipath, are removed; farther away, the height error from the elevation is too large to separate them from structures. A neighbourhood filter finally removes isolated returns, moving returns in a mostly static neighbourhood (typical multipath ghosts) and returns whose Doppler residual departs from their neighbours'.

\textbf{Anchors and local encoding.} Farthest point sampling would select isolated returns, mostly multipath. Space
is instead divided into voxels of \qty{1}{\meter}, each represented by its most static return,
\begin{equation}
    \mathbf{a}_v = \operatorname*{arg\,min}_{\mathbf{p} \in \mathcal{V}_v} \lvert \tilde{v}_r(\mathbf{p}) \rvert ,
    \label{eq:anchor}
\end{equation}
and the $M = 384$ most static anchors are serialised in raster order. Each anchor is described by its $K = 8$
nearest returns, whose relative position and radar signature follow separate paths; the intensity is encoded by its
rank in the cloud, which makes it invariant to the quantity reported by the sensor. The neighbours are pooled with
learned confidences, whose mean $c_j$ is kept for each anchor.

\textbf{Correlation and encoding.} The anchors of frame $k-1$ are shifted by the displacement measured by the radar
itself,
\begin{equation}
    \hat{\mathbf{t}}_k = \mathbf{R}_{\mathcal{B}\mathcal{R}} \, \bar{\mathbf{v}}_k \, \Delta t_k ,
    \qquad
    \tilde{\mathbf{a}}_{k-1,j} = \mathbf{a}_{k-1,j} - \hat{\mathbf{t}}_k ,
    \label{eq:prealign}
\end{equation}
where $\hat{\mathbf{t}}_k$ is the translation between the two scans predicted from the Doppler, $\bar{\mathbf{v}}_k$ is the mean ego-velocity of the two scans, $\mathbf{R}_{\mathcal{B}\mathcal{R}}$ the rotation from the radar to the body frame and $\Delta t_k$ the interval between the scans. Each shifted anchor $\tilde{\mathbf{a}}_{k-1,j}$ is where a static anchor would appear in frame $k$ under a pure translation. The correlation thus measures the rotation and the residual of the Doppler translation. The geometric and kinematic descriptors are correlated separately with
the 16 nearest anchors within a radius growing with $\Delta t_k$, and an auxiliary scene flow head, supervised during
training, ties the correlation to physical displacements. Five bidirectional Mamba blocks mix the anchors, which form
a set rather than a sequence, and a pooling weighted by $c_j$ yields the frame token $\mathbf{z}_k$, to which the
Doppler velocities and their inlier fractions are added; three Mamba-3 layers then provide the temporal
context. A rotation head reads these tokens, and its heading increment is the radar measurement of the yaw filter.

\subsection{Fusion and Pose Decoding}
\label{sec:fusion}

\textbf{Uncertainty-gated fusion.} The tokens $\mathbf{s}_k$ and $\mathbf{z}_k$ are projected to a common space,
giving $\boldsymbol{\tau}^{I}_k$ and $\boldsymbol{\tau}^{R}_k$, and a small network per modality estimates the
variance of its translation from the token and from descriptors of its reliability: the time since the last stop and
the regime of motion for the inertial branch; the Doppler coherence, the conditioning of the Doppler estimate and the
anchor confidences for the radar. The two tokens are fused into the token $\boldsymbol{\tau}_k$ of frame $k$, the only input of the backbone:
\begin{equation}
    g_k = \frac{\sigma_I^2}{\sigma_I^2 + \sigma_R^2} , \qquad
    \boldsymbol{\tau}_k = (1 - g_k) \, \boldsymbol{\tau}^{I}_k + g_k \, \boldsymbol{\tau}^{R}_k ,
    \label{eq:gate}
\end{equation}
and a missing modality sets $g_k$ to 0 or 1. The variances are learned by a Gaussian negative log-likelihood and the
gate carries no gradient, so that the weight follows the estimated reliability rather than the pose objective.

\textbf{Continuous-time backbone.} The tokens are not equally spaced in time: the interval $\Delta t_k$ from the previous frame changes with the jitter of the sensor, with dropped scans and with the radar rate. Each fused token $\boldsymbol{\tau}_k$ is therefore augmented with a learned embedding of $[\Delta t_k, \log \Delta t_k]$. In a selective SSM the discretisation step, which sets how much of the state is kept and how much of the new token enters it, is computed from the input. The logarithm matches this discretisation: the step is obtained through a softplus, which for the small steps of Mamba behaves as an exponential, so that a term in $\log \Delta t_k$ in its input lets the step scale with the time actually elapsed. Three causal Mamba-3 layers with SwiGLU blocks then decode the translation $\Delta \mathbf{p}_k$.

\textbf{Yaw filter.} A second KF estimates the heading bias of the gyroscope, and a gain error of the radar heading. It is updated by windows of about
\qty{10}{\second} of motion, comparing the headings integrated from the gyroscope, $\Psi_I$, and from the radar
rotation head, $\Psi_R$, and by every stop of the vehicle lasting at least \qty{0.2}{\second}, over which the gyroscope integrates the bias
alone. Over an event of duration $T$ the two measurements are
\begin{equation}
    z_R = \frac{\Psi_I - \Psi_R}{T} , \qquad z_S = \frac{\Psi_I}{T} .
    \label{eq:yaw}
\end{equation}
The noise is learned as in the pitch and roll filter, with the adaptive factor of \cref{eq:tilt_noise} applied to the
radar windows only, so that the network cannot suppress the stops, the only direct observation of the bias. Every component is causal.

\subsection{Training}
\label{sec:training}

The modules are trained in five stages, in order of dependency: pitch and roll filter, inertial branch, radar branch,
yaw filter and fusion, each freezing the previous ones. The radar branch learns on clouds accumulated by the
same inertial branch used at inference, and the fusion variances describe fixed branches.

Each translation step is supervised by a Huber loss~\cite{huber1964robust}, and the radar rotation by the distance
between unit quaternions, the two being balanced by learned log-variances~\cite{kendall2018multitask}. A per-step
loss barely sees a systematic error, which grows linearly with the number of steps over which it accumulates while a
random one grows with its square root; a frame-to-window term therefore compares the motion composed over a run of
$h$ consecutive steps starting at step $a$ with the reference one,
\begin{equation}
    \mathcal{L}^{\text{FtW}}_{t} = \Big\langle \frac{1}{h} \Big\lVert \sum_{k=a+1}^{a+h} \mathbf{R}^{\text{gt}}_{a:k-1}
    \big( \Delta \mathbf{p}_k - \Delta \mathbf{p}^{\text{gt}}_k \big) \Big\rVert^2 \Big\rangle_{a,h} ,
    \label{eq:ftw}
\end{equation}
where $\mathbf{R}^{\text{gt}}_{a:k-1}$ is the reference rotation from step $a$ to step $k-1$, the division by $h$
lets the systematic error grow with the horizon, and $\langle\cdot\rangle_{a,h}$ averages over the runs within the window and over a few horizons. An analogous term acts on the rotation. The radar rotation is further constrained to vanish at standstill and to have unit gain,
\begin{equation}
    \begin{gathered}
    \mathcal{L}^{\text{still}} = \Big\langle \tfrac{1}{4} \Big\lVert \sum_{k \in \mathcal{S}} \big( \mathbf{r}_k - \mathbf{r}^{\text{gt}}_k \big) \Big\rVert^2 \Big\rangle_{\mathcal{S}} ,
    \\
    \mathcal{L}^{\text{gain}} = (s-1)^2 , \quad
    s = \frac{\sum_k \mathbf{r}_k^{\top} \mathbf{r}^{\text{gt}}_k}{\sum_k \lVert \mathbf{r}^{\text{gt}}_k \rVert^2} ,
    \end{gathered}
    \label{eq:still_gain}
\end{equation}
with $\mathbf{r}_k$ the rotation vector of step $k$ and $\mathcal{S}$ the stretches at standstill; the error accumulated over a stretch is the bias, and a gain $s<1$ is the shrinkage that a per-step loss on noisy inputs favours. The scene flow $\mathbf{f}_j$ of each anchor of frame $k-1$ is supervised by the rigid flow of the reference motion, weighted by the anchor confidence $c_j$,
\begin{equation}
    \begin{gathered}
    \mathcal{L}^{\text{sf}} = \big\langle c_j \, \rho\big( \lVert \mathbf{f}_j - \mathbf{f}^{\text{gt}}_j \rVert \big) - \lambda \log c_j \big\rangle_j ,
    \\
    \mathbf{f}^{\text{gt}}_j = \mathbf{R}^{\text{gt}\top} \big( \mathbf{a}_j - \Delta \mathbf{p}^{\text{gt}}_k \big) - \mathbf{a}_j ,
    \end{gathered}
    \label{eq:sceneflow}
\end{equation}
with $\rho$ the Huber function. The filters are trained through their recursion with the likelihood of their error $\mathbf{e}$ after each update and a task term,
\begin{equation}
    \mathcal{L}^{\text{KF}} = \tfrac{1}{2} \big\langle \mathbf{e}^{\top} \mathbf{P}^{-1} \mathbf{e} + \log\det \mathbf{P} \big\rangle + \lambda \big\langle \varepsilon^2 \big\rangle ,
    \label{eq:kf_loss}
\end{equation}
with $\varepsilon$ the tilt error for the pitch and roll filter and the yaw error over windows of fixed duration for the yaw filter. The inertial windows are resampled and the radar scans decimated or dropped, so that the
network receives varying intervals.

\section{Experimental Evaluation}
\label{sec:experiments}

\subsection{Datasets and Metrics}
\label{sec:datasets}

\textbf{HeRCULES.} \method is trained and evaluated on HeRCULES~\cite{hercules2025}, recorded with a Continental
ARS548 4D radar at \qty{20}{\hertz} and an Xsens MTi-300 IMU at \qty{100}{\hertz}, with a reference trajectory from
an RTK-GNSS/INS unit, recorded only with a fixed GNSS solution, from which the dataset derives the pose of each
sensor. We take the LiDAR pose as the body frame: the radar and inertial measurements are expressed in it through the
calibrated extrinsics, and the estimates are evaluated against its trajectory (the LiDAR data are not used). Of the 19 sequences with inertial data, 13 are used for training (\qty{31.7}{\kilo\meter}), 3 for
validation (\qty{6.2}{\kilo\meter}) and 3 for testing (\qty{7.7}{\kilo\meter}), with every environment represented
in training; the two sequences without inertial data are used only to pre-train the radar branch. The test set
covers three conditions: Mountain~03 (day, snow, \qty{3}{\kilo\meter}), Sports Complex~02 (night, cloud, \qty{0.7}{\kilo\meter}) and River Island~01 (day, clear, \qty{4}{\kilo\meter}).

\textbf{MSC-RAD4R.} Generalisation is assessed on MSC-RAD4R~\cite{choi2023mscrad4r}, recorded with a different
vehicle, an Oculii Eagle radar at about \qty{15}{\hertz} and an IMU at \qty{200}{\hertz}, on three sequences, one per
environment: LoopA0 (day, clear, \qty{2.6}{\kilo\meter}), UrbanF0 (day, clear, \qty{1.4}{\kilo\meter}) and RuralB2 (day, snow, \qty{2.4}{\kilo\meter}).

\textbf{Metrics.} The ATE is computed after $SE(3)$ alignment and averaged over the
sequences with the geometric mean (ATE means reported in the following). The segment errors
follow the KITTI protocol~\cite{geiger2012kitti}, averaging the translational error $t$ [\%] and the rotational error
$r$ [\si{\degree}/\qty{100}{\meter}] over all the segments from 100 to \qty{800}{\meter}. The scale error is the
deviation from one of the median ratio of estimated to reference step length over the frames in motion.

\subsection{Baselines}
\label{sec:baselines}

\method is compared with four methods, one per family: Go-RIO~\cite{yang2025gorio}, a pose graph
combining the continuous integration of Doppler and inertial velocity with ICP, the strongest model-based
radar-inertial odometry; EKF-RIO-TC~\cite{ekfriotc}, an error-state EKF fusing the IMU with the Doppler ego-velocity;
4DRadarSLAM~\cite{zhang20234dradarslam}, radar-only scan matching with probabilistic GICP, with loop closure disabled;
and CAO-RONet~\cite{li2025caoronet}, a learned radar-only odometry also built on Mamba, retrained on our splits. Each
method keeps the parameters of its authors, and only those depending on the sensor are tuned, on training sequences,
and then frozen. On MSC-RAD4R, Go-RIO and 4DRadarSLAM run on the original recordings with the configuration of their
authors for this radar, which for Go-RIO was tuned on sequences of the dataset; EKF-RIO-TC is tuned again on two training sequences, and CAO-RONet is retrained on 31 sequences with rotation labels from the
integrated gyroscope, since the reference heading of the dataset is derived from the RTK course. All trajectories are brought to the LiDAR frame, resampled at the radar timestamps and evaluated against the same reference;
EKF-RIO-TC, whose RANSAC is randomised, is averaged over ten runs.

\subsection{Implementation Details}
\label{sec:implementation}
All networks are implemented in PyTorch with the Mamba layers of \texttt{mamba\_ssm} and trained on a single NVIDIA A100 (\qty{64}{\giga\byte}); the two KFs are trained on CPU through their recursion. The stages are trained in the order of \cref{sec:training} with the settings of \cref{tab:hyperparams}. The inertial branch is trained in two phases: at the native rate, with the per-step and frame-to-window losses for translation; then with the sampling interval as input and windows resampled by factors from 0.5 to 2. The radar branch is trained with the per-step and scene-flow losses only, also on the sequences without inertial data, whose scans are accumulated with a replay of the inertial error; it is then fine-tuned with the frame-to-window, standstill and gain terms of \cref{sec:training}. The neural modules use AdamW with a weight decay of $10^{-4}$, none on the learned log-variances, whose learning rate is $100\times$ larger, and gradient clipping at $1.0$; the KFs use Adam without weight decay. The loss weights $\lambda$ are not searched: each is set so that its term contributes \qtyrange{10}{30}{\percent} of the gradient norm of the main loss at initialisation. The Mamba layers of the branches have state dimension $16$, head dimension $64$ and MIMO rank $4$; those of the backbone have state dimension $32$ and head dimension $32$. Every checkpoint is selected on the validation sequences: the segment error with averaged weights for the inertial branch, the per-step translation error for the radar branch and the fusion. Training runs in bfloat16 mixed precision, with the Mamba parameters, the pose composition and the filters in single precision. \method{} counts \num{13.8}M parameters.

\begin{table}[t]
\centering
\caption{Training settings per stage. $^\dagger$Accumulated over 8 steps of 8 windows. cos.: linear warm-up and cosine decay to \qty{1}{\percent} of the peak. EMA horizon in epochs.}
\label{tab:hyperparams}
\setlength{\tabcolsep}{4pt}
\begin{tabular}{lccccc}
\toprule
Stage & Epochs & Optimiser & Learning rate & Batch & EMA \\
\midrule
Pitch \& roll KF & 40  & Adam  & $3{\times}10^{-3}$ const. & 1 seq. & -- \\
Inertial branch  & 500 & AdamW & $10^{-4}$ cos. & 256 & 3 \\
Radar branch     & 200 & AdamW & $10^{-4}$ cos. & 64$^\dagger$ & 3 \\
Yaw KF           & 100 & Adam  & $3{\times}10^{-3}$ const. & 1 seq. & -- \\
Fusion           & 100 & AdamW & $10^{-4}$ cos. & 64$^\dagger$ & 3 \\
\bottomrule
\end{tabular}
\end{table}

\subsection{Results on HeRCULES}
\label{sec:res_hercules}

\begin{table*}[t]
\centering
\caption{Odometry on the HeRCULES test sequences. ATE [m], $t$ [\%], $r$ [\si{\degree}/\qty{100}{\meter}]. R: radar, I: IMU. Best values in bold.}
\label{tab:hercules}
\setlength{\tabcolsep}{4pt}
\begin{tabular}{llccccccccccccc}
\toprule
& & \multicolumn{3}{c}{Mountain 03} & \multicolumn{3}{c}{Sports Complex 02} & \multicolumn{3}{c}{River Island 01} & \multicolumn{3}{c}{Mean} \\
\cmidrule(lr){3-5} \cmidrule(lr){6-8} \cmidrule(lr){9-11} \cmidrule(lr){12-14}
Method & Sensors & ATE & $t$ & $r$ & ATE & $t$ & $r$ & ATE & $t$ & $r$ & ATE & $t$ & $r$ \\
\midrule
CAO-RONet~\cite{li2025caoronet}             & R   & 97.65  & 9.90  & 3.22  & 15.26 & 11.22 & 6.39  & 97.89  & 13.73 & 3.51  & 52.64  & 11.62 & 4.38 \\
4DRadarSLAM~\cite{zhang20234dradarslam}     & R   & 486.51 & 45.55 & 16.50 & 28.13 & 21.75 & 18.71 & 560.34 & 43.28 & 12.81 & 197.20 & 36.86 & 16.01 \\
EKF-RIO-TC~\cite{ekfriotc}                  & R+I & 205.11 & 24.05 & 5.13  & 8.21  & 5.15  & 0.98  & 186.55 & 24.64 & 5.93  & 67.98  & 17.95 & 4.01 \\
Go-RIO~\cite{yang2025gorio}                 & R+I & 50.52  & 3.64  & 1.44  & 9.63  & 4.47  & 3.01  & 97.38  & 18.36 & 2.68  & 36.18  & 8.82  & 2.37 \\
\midrule
\method                                     & R+I & \textbf{6.75} & \textbf{1.68} & \textbf{0.37} & \textbf{1.18} & \textbf{2.31} & \textbf{0.79} & \textbf{16.85} & \textbf{2.50} & \textbf{0.49} & \textbf{5.12} & \textbf{2.17} & \textbf{0.55} \\
\bottomrule
\end{tabular}
\end{table*}

\begin{figure*}[t]
\centering
\includegraphics[width=\textwidth]{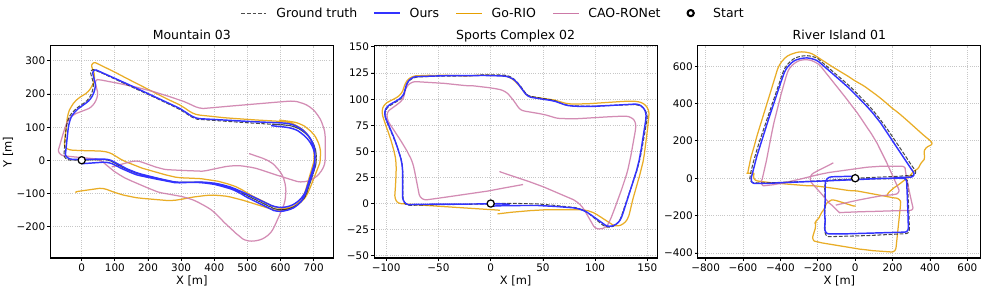}
\caption{Odometry of \method and of the baselines on the HeRCULES test sequences, after $SE(3)$ alignment.}
\label{fig:hercules_traj}
\end{figure*}

\Cref{tab:hercules} and \cref{fig:hercules_traj} compare \method with the baselines. \method obtains the lowest error on every sequence and metric: its mean ATE is \qty{86}{\percent} lower than that of Go-RIO, the strongest baseline, and ten times lower than that of CAO-RONet, the other Mamba-based network. On Mountain~03, the sequence with the largest elevation changes, much of the error of Go-RIO is vertical (\qty{39.3}{\meter}), consistent with an elevation bias of the radar Doppler, whereas \method keeps it below \qty{3}{\meter}. On River Island~01, the longest, Go-RIO and CAO-RONet reach about \qty{98}{\meter}, while the segment error of \method stays at \qty{2.50}{\percent}; over such a route the vertical drift grows, since elevation is the axis that a 4D radar resolves worst, with a narrow field of view and a coarse resolution in elevation. EKF-RIO-TC and 4DRadarSLAM, which diverge on the two long sequences, are omitted from \cref{fig:hercules_traj}.

\begin{table}[t]
\centering
\caption{Segment errors of \method on the HeRCULES test sequences per segment length. $t$ [\%], $r$ [\si{\degree}/\qty{100}{\meter}].}
\label{tab:hercules_seg}
\setlength{\tabcolsep}{4pt}
\begin{tabular}{ccccccc}
\toprule
& \multicolumn{2}{c}{Mountain 03} & \multicolumn{2}{c}{Sports Complex 02} & \multicolumn{2}{c}{River Island 01} \\
\cmidrule(lr){2-3} \cmidrule(lr){4-5} \cmidrule(lr){6-7}
L [m] & $t$ & $r$ & $t$ & $r$ & $t$ & $r$ \\
\midrule
100 & 1.94 & 0.78 & 2.56 & 1.21 & 3.30 & 1.17 \\
200 & 1.81 & 0.49 & 2.54 & 0.78 & 2.81 & 0.65 \\
300 & 1.75 & 0.38 & 2.40 & 0.63 & 2.53 & 0.47 \\
400 & 1.69 & 0.29 & 2.32 & 0.59 & 2.25 & 0.36 \\
500 & 1.64 & 0.25 & 1.85 & 0.46 & 2.21 & 0.31 \\
600 & 1.60 & 0.23 & 1.20 & 0.47 & 2.21 & 0.26 \\
700 & 1.52 & 0.22 & 0.45 & 0.43 & 2.21 & 0.22 \\
800 & 1.40 & 0.21 & --   & --   & 2.19 & 0.19 \\
\bottomrule
\end{tabular}
\end{table}

For completeness, \cref{tab:hercules_seg} also reports the KITTI segment errors by length. Both errors decrease with the length on every sequence, as expected from an error that does not accumulate systematically. The rotational error decreases by a factor of three to six: the heading error does not grow with the distance, as expected from a heading anchored by the yaw KF to the radar rather than integrated from the gyroscope.

\subsection{Ablation Study}
\label{sec:ablation}
\Cref{tab:ablation} evaluates each branch alone, with the weights and inputs it has within the full system. The two branches have complementary strengths, and each alone is less accurate than the fusion. The inertial branch integrates the heading from the gyroscope, whose yaw bias is observed only by the yaw KF through the radar and the stops, so that its error depends on the bias of each sequence and reaches \qty{95.5}{\meter} on River Island~01; its speed is also observable only indirectly. The radar branch measures the speed through the Doppler and has a lower translational error on every sequence, but a larger rotational error on average. The fusion lowers the ATE by 53 to \qty{78}{\percent} on every sequence with respect to the best branch, and the mean segment errors by more than \qty{40}{\percent}. Nevertheless, even alone each branch is more accurate than all the baselines of \cref{tab:hercules}, and the radar branch, with a mean ATE of \qty{14.84}{\meter}, $t$ of \qty{3.67}{\percent} and $r$ of \qty{1.52}{\degree}/\qty{100}{\meter}, reduces those of Go-RIO by 59, 58 and \qty{36}{\percent}.

\begin{table}[t]
\centering
\caption{Ablation on the HeRCULES test sequences: ATE [m] per sequence and mean ATE [m], $t$ [\%], $r$ [\si{\degree}/\qty{100}{\meter}].}
\label{tab:ablation}
\setlength{\tabcolsep}{3.5pt}
\begin{tabular}{lcccccc}
\toprule
& \multicolumn{3}{c}{ATE} & \multicolumn{3}{c}{Mean} \\
\cmidrule(lr){2-4} \cmidrule(lr){5-7}
Configuration & M03 & SC02 & RI01 & ATE & $t$ & $r$ \\
\midrule
Inertial branch & 14.87 & 5.31 & 95.51 & 19.61 & 5.71 & 1.31 \\
Radar branch    & 16.76 & 5.45 & 35.75 & 14.84 & 3.67 & 1.52 \\
Full system     & 6.75 & 1.18 & 16.85 & 5.12 & 2.17 & 0.55 \\
\bottomrule
\end{tabular}
\end{table}

\subsection{Generalisation to MSC-RAD4R}
\label{sec:res_msc}
\begin{figure*}[t]
\centering
\includegraphics[width=\textwidth]{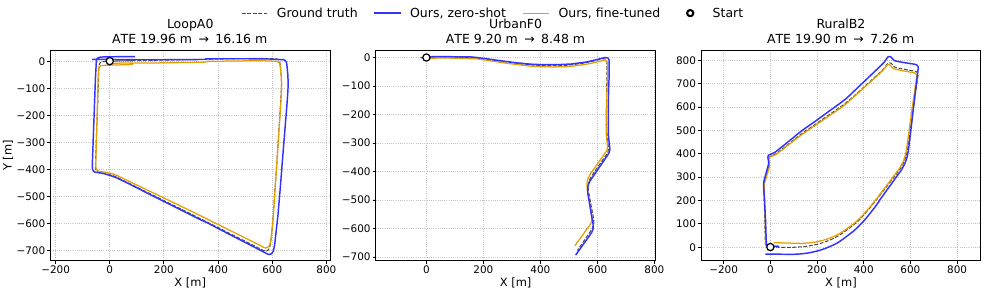}
\caption{Odometry of \method on MSC-RAD4R, zero-shot and with the inertial branch fine-tuned, after $SE(3)$ alignment.}
\label{fig:msc_traj}
\end{figure*}
The model trained on HeRCULES is applied to MSC-RAD4R without retraining, although vehicle, IMU and radar change: the Oculii Eagle has a different field of view, a much higher density than the ARS548, and an intensity that encodes the signal-to-noise ratio instead of the radar cross-section. The adaptive window of \cref{eq:window} reduces to $n = 1$, since one Eagle scan holds about as many returns as a training window.

In zero-shot, the fusion is what makes the transfer possible. The inertial branch alone, which reads the inertial signature of the training vehicle, overestimates the distance by \qty{46.7}{\percent} on average; the full system, which through the gate relies on the radar Doppler velocity, keeps the scale error at \qty{3.1}{\percent} and lowers the ATE by \qty{92}{\percent}, to \qty{15.40}{\meter}. \method thus has a lower mean ATE and lower segment errors than all the baselines (\cref{tab:msc}); Go-RIO, tuned on sequences of this dataset, is more accurate only on RuralB2. A system trained on another dataset matches a method designed and tuned for this radar. 4DRadarSLAM loses the scale on the fast loop of LoopA0, EKF-RIO-TC diverges, and CAO-RONet, though retrained here, drifts in heading, since its rotation comes from the radar alone. The residual error comes mainly from the inertial branch, the component most tied to the training platform. Fine-tuning \emph{only} this branch on 15 of the 39 sequences (\qty{15.8}{\kilo\meter}), with the radar branch, the KFs and the fusion left zero-shot, brings its scale error to \qty{7.3}{\percent} and that of the full system to \qty{1.1}{\percent}, as on HeRCULES. The mean ATE falls by \qty{35}{\percent}, from 15.40 to \qty{9.99}{\meter}, about half that of Go-RIO, and \method becomes the most accurate on every sequence (\cref{fig:msc_traj}): RuralB2 drops by \qty{64}{\percent}, to \qty{7.26}{\meter} against \qty{12.59}{\meter} of Go-RIO, and LoopA0 and UrbanF0 by \qty{19}{\percent} and \qty{8}{\percent}. The translational error falls from 9.48 to \qty{8.30}{\percent}, below the \qty{9.72}{\percent} of Go-RIO, while the rotational one stays at \qty{1.85}{\degree}/\qty{100}{\meter}, the lowest overall.

\begin{table}[t]
\centering
\caption{Odometry on MSC-RAD4R. ATE [m] per sequence and mean ATE [m], $t$ [\%], $r$ [\si{\degree}/\qty{100}{\meter}]. ZS: zero-shot; FT: inertial branch fine-tuned, radar branch and fusion zero-shot. Best zero-shot values in bold.}
\label{tab:msc}
\setlength{\tabcolsep}{3pt}
\begin{tabular}{lcccccc}
\toprule
& \multicolumn{3}{c}{ATE} & \multicolumn{3}{c}{Mean} \\
\cmidrule(lr){2-4} \cmidrule(lr){5-7}
Method & LoopA0 & UrbanF0 & RuralB2 & ATE & $t$ & $r$ \\
\midrule
CAO-RONet~\cite{li2025caoronet}         & 107.22 & 23.23  & 199.51 & 79.20  & 15.46 & 4.97 \\
4DRadarSLAM~\cite{zhang20234dradarslam} & 194.95 & 13.39  & 22.52  & 38.89  & 16.36 & 3.03 \\
EKF-RIO-TC~\cite{ekfriotc}              & 315.64 & 100.40 & 216.43 & 190.00 & 40.19 & 10.34 \\
Go-RIO~\cite{yang2025gorio}             & 39.28  & 13.97  & \textbf{12.59} & 19.05 & 9.72 & 2.51 \\
\method (ZS)                            & \textbf{19.96} & \textbf{9.20} & 19.90 & \textbf{15.40} & \textbf{9.48} & \textbf{1.85} \\
\midrule
\method (FT)                            & 16.16  & 8.48   & 7.26   & 9.99   & 8.30  & 1.85 \\
\bottomrule
\end{tabular}
\end{table}

\begin{table}[t]
\centering
\caption{Segment errors of \method on MSC-RAD4R per segment length: $t$ [\%] zero-shot (ZS) and fine-tuned (FT), and $r$ [\si{\degree}/\qty{100}{\meter}], identical in the two cases.}
\label{tab:msc_seg}
\setlength{\tabcolsep}{3pt}
\begin{tabular}{ccccccccccc}
\toprule
& \multicolumn{3}{c}{LoopA0} & \multicolumn{3}{c}{UrbanF0} & \multicolumn{3}{c}{RuralB2} \\
\cmidrule(lr){2-4} \cmidrule(lr){5-7} \cmidrule(lr){8-10}
L [m] & $t_{\text{ZS}}$ & $t_{\text{FT}}$ & $r$ & $t_{\text{ZS}}$ & $t_{\text{FT}}$ & $r$ & $t_{\text{ZS}}$ & $t_{\text{FT}}$ & $r$ \\
\midrule
100 & 13.76 & 11.57 & 5.31 & 5.23 & 4.29 & 2.46 & 11.73 & 10.45 & 5.70 \\
200 & 13.20 & 11.06 & 2.98 & 4.88 & 4.19 & 1.40 & 11.96 & 10.51 & 3.03 \\
300 & 12.69 & 10.60 & 2.16 & 4.64 & 4.22 & 1.02 & 12.06 & 10.58 & 2.25 \\
400 & 11.50 & 9.62  & 1.60 & 4.45 & 4.31 & 0.81 & 12.62 & 10.92 & 1.80 \\
500 & 11.03 & 9.18  & 1.32 & 4.36 & 4.35 & 0.71 & 13.16 & 11.28 & 1.43 \\
600 & 10.92 & 9.30  & 1.11 & 4.21 & 4.32 & 0.56 & 12.99 & 11.29 & 1.28 \\
700 & 10.79 & 9.47  & 0.96 & 3.82 & 4.10 & 0.43 & 11.96 & 10.57 & 1.06 \\
800 & 10.82 & 9.76  & 0.86 & 2.69 & 3.16 & 0.30 & 10.09 & 8.92  & 0.99 \\
\midrule
All & 11.92 & 10.12 & 2.13 & 4.43 & 4.17 & 1.07 & 12.10 & 10.59 & 2.35 \\
\bottomrule
\end{tabular}
\end{table}

By length (\cref{tab:msc_seg}), $t$ does not decrease with the length as on HeRCULES: with the fine-tuning it stays between 9 and \qty{12}{\percent} on LoopA0 and RuralB2 and between 3 and \qty{4.4}{\percent} on UrbanF0. The fine-tuning lowers it at every length on LoopA0 and RuralB2, by 1.1 to 2.2 points, and on UrbanF0 up to \qty{500}{\meter}, beyond which it rises by at most 0.5 points. The rotational error is identical with and without fine-tuning, since the rotation comes from the gyroscope corrected by the two KFs, which act on the raw inertial measurements and on the radar heading; on MSC-RAD4R, where the window reduces to a single scan, not even the radar input depends on the inertial branch. As on HeRCULES, $r$ decreases with the length, by a factor of about six to eight from 100 to \qty{800}{\meter}, so that on short segments the residual error is dominated by the heading.

\subsection{Runtime}
\label{sec:runtime}
The online behaviour is measured with a causal streaming simulation, which replays the sensor streams in timestamp order including the queueing delays, on an NVIDIA RTX 4090 GPU and an Intel Core i9-13900KS CPU. The Mamba layers run in recurrent mode, a CPU worker for the Doppler fit, the accumulation and the filters runs alongside a GPU worker for the networks, and the recurrent steps and the cost volume are replayed as CUDA graphs. On HeRCULES, \method runs at \qty{60.4}{fps} at the median latency and \qty{41.0}{fps} at the 99th percentile, three and two times the rate of the radar, and on MSC-RAD4R at \qty{73.7}{fps} and \qty{47.2}{fps}, against a radar at \qty{15}{\hertz}, mainly because the window reduces to a single scan.

\section{Conclusions}
\label{sec:conclusions}
We presented \method, a learned radar-inertial odometry in which Mamba is the common temporal backbone of an inertial and a radar branch, fused per frame according to their learned uncertainty, with the rotation from the gyroscope corrected by learned KFs. On HeRCULES it is the most accurate method on every sequence and metric, and lowers the mean ATE, translational and rotational errors of the strongest baseline by 86, 75 and \qty{77}{\percent}. Each branch alone is already more accurate than all the baselines, and their fusion lowers the ATE by a further 53 to \qty{78}{\percent} on every sequence. On MSC-RAD4R, with a different vehicle and radar, it transfers zero-shot thanks to the fusion, which lowers the ATE of the inertial branch by \qty{92}{\percent}, and already has the lowest mean ATE and segment errors; with only its inertial branch fine-tuned, it becomes the most accurate method on every sequence and about halves the mean ATE of the best baseline. It runs at \qty{60}{fps} on a desktop GPU, three times the rate of the radar. The inertial branch is the component most tied to the training platform, and a short fine-tuning on part of the new data brings the accuracy back to the level of HeRCULES. Future work will train the inertial branch on several platforms jointly, add a second exteroceptive source to constrain the rotation, and deploy the system on embedded hardware.

\bibliographystyle{IEEEtran}
\bibliography{references}

@article{ekfriotc,
  title={{EKF}-Based Radar-Inertial Odometry With Online Temporal Calibration},
  author={Kim, Changseung and Bae, Geunsik and Shin, Woojae and Wang, Sen and Oh, Hyondong},
  journal={IEEE Robot. Autom. Lett.},
  volume={10},
  number={7},
  pages={7230--7237},
  year={2025}
}

@inproceedings{yang2025gorio,
  title={Ground-Optimized {4D} Radar-Inertial Odometry via Continuous Velocity Integration Using {G}aussian Process},
  author={Yang, Wooseong and Jang, Hyesu and Kim, Ayoung},
  booktitle={Proc. IEEE Int. Conf. Robot. Automat. (ICRA)},
  pages={3815--3821},
  year={2025}
}

@inproceedings{li2025caoronet,
  title={{CAO-RONet}: A Robust {4D} Radar Odometry With Exploring More Information From Low-Quality Points},
  author={Li, Zhiheng and Cui, Yubo and Huang, Ningyuan and Pang, Chenglin and Fang, Zheng},
  booktitle={Proc. IEEE Int. Conf. Robot. Automat. (ICRA)},
  pages={13014--13020},
  year={2025}
}

@article{equiro2026,
  title={{Equi-RO}: A {4D} {mmWave} Radar Odometry via Equivariant Networks},
  author={Han, Zeyu and Yang, Shuocheng and Zhu, Minghan and Zhang, Fang and Xu, Shaobing and Ghaffari, Maani and Wang, Jianqiang},
  journal={IEEE Robot. Autom. Lett.},
  volume={11},
  number={4},
  pages={4034--4041},
  year={2026}
}

@inproceedings{gu2024mamba,
  title={{Mamba}: Linear-Time Sequence Modeling With Selective State Spaces},
  author={Gu, Albert and Dao, Tri},
  booktitle={Proc. Conf. Lang. Modeling (COLM)},
  year={2024}
}

@inproceedings{mamba3_2026,
  title={{Mamba-3}: Improved Sequence Modeling Using State Space Principles},
  author={Lahoti, Aakash Sunil and Li, Kevin and Chen, Berlin and Wang, Caitlin and Bick, Aviv and Kolter, Zico and Dao, Tri and Gu, Albert},
  booktitle={Proc. Int. Conf. Learn. Representations (ICLR)},
  year={2026}
}

@inproceedings{hercules2025,
  title={{HeRCULES}: Heterogeneous Radar Dataset in Complex Urban Environment for Multi-Session Radar {SLAM}},
  author={Kim, Hanjun and Jung, Minwoo and Noh, Chiyun and Jung, Sangwoo and Song, Hyunho and Yang, Wooseong and Jang, Hyesu and Kim, Ayoung},
  booktitle={Proc. IEEE Int. Conf. Robot. Automat. (ICRA)},
  pages={4649--4656},
  year={2025}
}

@article{choi2023mscrad4r,
  title={{MSC-RAD4R}: {ROS}-Based Automotive Dataset With {4D} Radar},
  author={Choi, Minseong and Yang, Seunghoon and Han, Seungho and Lee, Yeongseok and Lee, Minyoung and Choi, Keun Ha and Kim, Kyung-Soo},
  journal={IEEE Robot. Autom. Lett.},
  volume={8},
  number={11},
  pages={7194--7201},
  year={2023}
}

@article{cadena2016SLAM,
  title={Past, Present, and Future of Simultaneous Localization and Mapping: Toward the Robust-Perception Age},
  author={Cadena, Cesar and Carlone, Luca and Carrillo, Henry and Latif, Yasir and Scaramuzza, Davide and Neira, Jos{\'e} and Reid, Ian and Leonard, John J.},
  journal={IEEE Trans. Robot.},
  volume={32},
  number={6},
  pages={1309--1332},
  year={2016}
}

@inproceedings{besl1992icp,
  title={Method for Registration of {3-D} Shapes},
  author={Besl, Paul J. and McKay, Neil D.},
  booktitle={Proc. SPIE Sensor Fusion IV: Control Paradigms and Data Structures},
  volume={1611},
  pages={586--606},
  year={1992}
}

@inproceedings{biber2003ndt,
  title={The Normal Distributions Transform: A New Approach to Laser Scan Matching},
  author={Biber, Peter and Stra{\ss}er, Wolfgang},
  booktitle={Proc. IEEE/RSJ Int. Conf. Intell. Robots Syst. (IROS)},
  volume={3},
  pages={2743--2748},
  year={2003}
}

@article{forster2017preintegration,
  title={On-Manifold Preintegration for Real-Time Visual--Inertial Odometry},
  author={Forster, Christian and Carlone, Luca and Dellaert, Frank and Scaramuzza, Davide},
  journal={IEEE Trans. Robot.},
  volume={33},
  number={1},
  pages={1--21},
  year={2017}
}

@inproceedings{qi2017pointnetpp,
  title={{PointNet++}: Deep Hierarchical Feature Learning on Point Sets in a Metric Space},
  author={Qi, Charles Ruizhongtai and Yi, Li and Su, Hao and Guibas, Leonidas J.},
  booktitle={Proc. Advances Neural Inf. Process. Syst. (NeurIPS)},
  volume={30},
  year={2017}
}

@inproceedings{wu2020pointpwc,
  title={{PointPWC-Net}: Cost Volume on Point Clouds for (Self-)Supervised Scene Flow Estimation},
  author={Wu, Wenxuan and Wang, Zhi Yuan and Li, Zhuwen and Liu, Wei and Fuxin, Li},
  booktitle={Proc. Eur. Conf. Comput. Vision (ECCV)},
  pages={88--107},
  year={2020}
}

@inproceedings{chen2018ionet,
  title={{IONet}: Learning to Cure the Curse of Drift in Inertial Odometry},
  author={Chen, Changhao and Lu, Xiaoxuan and Markham, Andrew and Trigoni, Niki},
  booktitle={Proc. AAAI Conf. Artif. Intell.},
  volume={32},
  number={1},
  year={2018}
}

@article{brossard2020ai,
  title={{AI-IMU} Dead-Reckoning},
  author={Brossard, Martin and Barrau, Axel and Bonnabel, Silv{\`e}re},
  journal={IEEE Trans. Intell. Veh.},
  volume={5},
  number={4},
  pages={585--595},
  year={2020}
}

@inproceedings{chen2019selective,
  title={Selective Sensor Fusion for Neural Visual-Inertial Odometry},
  author={Chen, Changhao and Rosa, Stefano and Miao, Yishu and Lu, Chris Xiaoxuan and Wu, Wei and Markham, Andrew and Trigoni, Niki},
  booktitle={Proc. IEEE/CVF Conf. Comput. Vision Pattern Recognit. (CVPR)},
  pages={10534--10543},
  year={2019}
}

@inproceedings{zhang20234dradarslam,
  title={{4DRadarSLAM}: A {4D} Imaging Radar {SLAM} System for Large-Scale Environments Based on Pose Graph Optimization},
  author={Zhang, Jun and Zhuge, Huayang and Wu, Zhenyu and Peng, Guohao and Wen, Mingxing and Liu, Yiyao and Wang, Danwei},
  booktitle={Proc. IEEE Int. Conf. Robot. Automat. (ICRA)},
  pages={8333--8340},
  year={2023}
}

@article{zhuang20234diriom,
  title={{4D iRIOM}: {4D} Imaging Radar Inertial Odometry and Mapping},
  author={Zhuang, Yuan and Wang, Binliang and Huai, Jianzhu and Li, Miao},
  journal={IEEE Robot. Autom. Lett.},
  volume={8},
  number={6},
  pages={3246--3253},
  year={2023}
}

@article{Wu2024efear,
  title={{EFEAR-4D}: Ego-Velocity Filtering for Efficient and Accurate {4D} Radar Odometry},
  author={Wu, Xiaoyi and Chen, Yushuai and Li, Zhan and Hong, Ziyang and Hu, Liang},
  journal={IEEE Robot. Autom. Lett.},
  volume={9},
  number={11},
  pages={9828--9835},
  year={2024}
}

@article{geomrio2026,
  title={Geometrically-Constrained Radar-Inertial Odometry via Continuous Point-Pose Uncertainty Modeling},
  author={Yang, Wooseong and Lee, Dongjae and Jung, Minwoo and Kim, Ayoung},
  journal={IEEE Robot. Autom. Lett.},
  volume={11},
  number={5},
  pages={6098--6105},
  year={2026}
}

@article{farrio2026,
  title={{FAR-RIO}: A Fast and Robust Radar-Inertial Odometry With Isotropic Uncertainty Model and Dual-Observation Update Pipeline},
  author={Zhen, Hang and Gao, Zhi and Jin, Ronghe and Guo, Xinyu and Lin, Feng},
  journal={IEEE Robot. Autom. Lett.},
  year={2026}
}

@article{clar2026claro,
  title={{ClaRO}: A Cluster-Based Method for Radar Odometry},
  author={Furuno, Eike and Megarajan, Pranav and Kowalski, Christian and Stratmann, Tim C. and Pfingsthorn, Max and Hein, Andreas},
  journal={IEEE Robot. Autom. Lett.},
  volume={11},
  pages={7158--7165},
  year={2026}
}

@article{lu20244dronet,
  title={Efficient Deep-Learning {4D} Automotive Radar Odometry Method},
  author={Lu, Shouyi and Zhuo, Guirong and Xiong, Lu and Zhu, Xichan and Zheng, Lianqing and He, Zihang and Zhou, Mingyu and Lu, Xinfei and Bai, Jie},
  journal={IEEE Trans. Intell. Veh.},
  volume={9},
  number={1},
  pages={879--892},
  year={2024}
}

@inproceedings{s4_model_2022,
  title={Efficiently Modeling Long Sequences With Structured State Spaces},
  author={Gu, Albert and Goel, Karan and R{\'e}, Christopher},
  booktitle={Proc. Int. Conf. Learn. Representations (ICLR)},
  year={2022}
}

@inproceedings{pointmamba2024,
  title={{PointMamba}: A Simple State Space Model for Point Cloud Analysis},
  author={Liang, Dingkang and Zhou, Xin and Xu, Wei and Zhu, Xingkui and Zou, Zhikang and Ye, Xiaoqing and Tan, Xiao and Bai, Xiang},
  booktitle={Proc. Advances Neural Inf. Process. Syst. (NeurIPS)},
  volume={37},
  pages={32653--32677},
  year={2024}
}

@inproceedings{wang2024mambavo,
  title={{MambaVO}: Deep Visual Odometry Based on Sequential Matching Refinement and Training Smoothing},
  author={Wang, Shuo and Li, Wanting and Wang, Yongcai and Fan, Zhaoxin and Huang, Zhe and Cai, Xudong and Zhao, Jian and Li, Deying},
  booktitle={Proc. IEEE/CVF Conf. Comput. Vision Pattern Recognit. (CVPR)},
  pages={1252--1262},
  year={2025}
}

@article{ssvio2026,
  title={{SS-VIO}: A Novel Cross Modal State Space Visual Inertial Odometry},
  author={Qin, Wenyuan and Lin, Zhi and Bai, Lu and Yao, Shaojun and Xu, Hao and Dong, Xiwang},
  journal={IEEE Robot. Autom. Lett.},
  volume={11},
  number={2},
  pages={2010--2017},
  year={2026}
}

@inproceedings{kellner2013instantaneous,
  title={Instantaneous Ego-Motion Estimation Using {D}oppler Radar},
  author={Kellner, Dominik and Barjenbruch, Michael and Klappstein, Jens and Dickmann, J{\"u}rgen and Dietmayer, Klaus},
  booktitle={Proc. IEEE Int. Conf. Intell. Transp. Syst. (ITSC)},
  pages={869--874},
  year={2013}
}

@article{huber1964robust,
  title={Robust Estimation of a Location Parameter},
  author={Huber, Peter J.},
  journal={Ann. Math. Statist.},
  volume={35},
  number={1},
  pages={73--101},
  year={1964}
}

@inproceedings{kendall2018multitask,
  title={Multi-Task Learning Using Uncertainty to Weigh Losses for Scene Geometry and Semantics},
  author={Kendall, Alex and Gal, Yarin and Cipolla, Roberto},
  booktitle={Proc. IEEE/CVF Conf. Comput. Vision Pattern Recognit. (CVPR)},
  pages={7482--7491},
  year={2018}
}

@inproceedings{geiger2012kitti,
  title={Are We Ready for Autonomous Driving? {T}he {KITTI} Vision Benchmark Suite},
  author={Geiger, Andreas and Lenz, Philip and Urtasun, Raquel},
  booktitle={Proc. IEEE Conf. Comput. Vision Pattern Recognit. (CVPR)},
  pages={3354--3361},
  year={2012}
}

\end{document}